\documentclass[10pt,journal,letterpaper]{IEEEtran}
\usepackage[T1]{fontenc}
\usepackage{amsmath,amssymb,booktabs,tabularx,array,tikz,cite}
\usetikzlibrary{arrows.meta,positioning}
\usepackage[hidelinks]{hyperref}
\hypersetup{pdftitle={Recursive Self-Improvement in Embodied Agents},pdfsubject={A survey of robot learning and experimental evidence},pdfauthor={He Zhaoqing, Hang Li, Xian Pu, Li Wang}}
\newcolumntype{Y}{>{\raggedright\arraybackslash}X}
\newcolumntype{P}[1]{>{\raggedright\arraybackslash}p{#1}}
\begin{document}
\bstctlcite{IEEEsettings}
\title{Recursive Self-Improvement in Embodied Agents:\\What the Robot Experiments Show}
\author{He~Zhaoqing\textsuperscript{*},\quad Hang~Li,\quad Xian~Pu,\quad Li~Wang\\[0.4ex]
  {\normalsize China Academy of Information and Communications Technology, Beijing, 100191, China}\\[0.2ex]
  {\normalsize \textsuperscript{*}Corresponding author. E-mail: \href{mailto:zhaoqinghe0618@163.com}{zhaoqinghe0618@163.com}}}
\markboth{Recursive Self-Improvement in Embodied Agents}{Recursive Self-Improvement in Embodied Agents}
\maketitle
\begin{abstract}
A robot can get better at a task while the procedure that teaches it remains fixed. Recursive self-improvement raises a further question. Can experience change how the robot conducts its next learning experiment, and does the change yield more learning for the same resources? This survey examines that question across robot policies, skill libraries, reward and curriculum design, agent-written training code, and hardware redesign. It traces each reported gain to the artifact that changed, the environment that supplied feedback, and the comparison used to evaluate it. Physical experiments show that robots can collect targeted experience, reuse repairs, and improve policies through repeated trials. Simulated studies offer stronger controls over inheritance, retries, and revisions to the improvement procedure itself. One direct test found that a revised procedure produced useful controllers more often, but its advantage remained unresolved across independent runs. We outline a paired experimental design that measures the value of inherited procedures while accounting for robot time, resets, human assistance, and regression on earlier tasks.
\end{abstract}

\section{Introduction}
\IEEEPARstart{A}{ failed} grasp can teach a robot at least three things. The next attempt might succeed if the wrist approaches from a different angle. A reusable skill might record how to choose that angle from a camera view. Or the learning system might change its diagnostic procedure so that, the next time a grasp fails, it tests for visual occlusion before requesting another demonstration. All three changes can increase task success. Only the third directly changes how a later learning problem is investigated. Even then, the new procedure could cost more trials than it saves.

Experiments now permit a sharper distinction. ENPIRE connects policy development to resets, verification, and repeated execution on physical robots. A coding agent can revise training infrastructure in response to the results of those trials~\cite{enpire}. In a separate study of simulated household manipulation, an agent spent 123 rounds improving a skill library, yet never put the target object on the required refrigerator shelf~\cite{stop}. A third system explicitly edited the instructions that guided future edits to a simulated arm's controller. It retained one revised method, but three independent learning runs per method left its advantage uncertain~\cite{harness}. These studies measure different outcomes. The first demonstrates that physical experiments can drive code changes, the second exposes a failure of accumulation, and the third tests whether the procedure for making changes improved.

The distinction matters in robotics because an experiment changes the conditions of the next one. A failed attempt can move the target out of reach, damage a test object, or produce a useful recovery example. A person who resets the scene can quietly remove the hardest initial states from the training distribution. In simulation the investigator can usually restore state exactly. On hardware, restoring state is itself a skill, an operating expense, and sometimes a source of bias~\cite{reset,medal}. Thus the location of feedback matters as much as the location of the final demonstration.

Recent surveys provide complementary starting points. Feng \emph{et al.} organize self-evolving embodied systems by changes to software and physical embodiment~\cite{evolving}. Han \emph{et al.} distinguish persistent capability, revision of an improvement process, and evidence that the revised process is better~\cite{physurvey}. Dong \emph{et al.} consider how curricula might connect virtual agency to physical environments of increasing complexity~\cite{eva}. We build on those distinctions and follow specific experiments down to their comparison groups. What survives a reset? Who or what changes the next experiment? Which observation would distinguish an improved learner from a particularly good policy, skill, or mechanical design?

\section{Scope and Analytical Framework}
\subsection{Literature selection}
This is a structured narrative review of English-language work available by December~4, 2026. We queried OpenAlex through ResearchClaw using three phrases: \emph{recursive self-improvement embodied agents}, \emph{agentic robot policy self-improvement}, and \emph{autonomous robot learning real world}. We examined the first 18 returned records per query, with overlap between queries. We supplemented these results with searches of arXiv, author project pages, and proceedings using system names and terms for reset learning, reward design, curriculum generation, skill inheritance, harness revision, and hardware redesign. Requiring the word \emph{recursive} in the title would miss much of the earlier robot-learning literature. Ranking all candidates by accumulated citations would conversely favor older work over recent direct tests.

We selected empirical work when an action changed an environment and its outcome informed a retained artifact or a subsequent experiment. We included earlier methodological work where it clarified a comparison and used recent surveys to locate competing definitions. For central cases we checked the original experiment descriptions, including the physical or simulated setting, unit of analysis, and stated limitations. We cite the version consulted for preprints. Our synthesis is selective, with substantial coverage of manipulation and English-language preprints. It estimates neither the prevalence of RSI in robotics nor an average effect across benchmarks. The newest studies have had little time for independent replication.

\subsection{The object of improvement}
The 48 works discussed here span 2006--2026. Table~\ref{tab:map} compares representative mechanisms. We use \emph{vision--language--action model} (VLA) for a policy mapping observations and language to actions, and \emph{recursive self-improvement} (RSI) for changes that feed back into a subsequent improvement process. The strength of an RSI claim depends on which part of that process changed and how its contribution was tested.

\begin{figure}[t]
\centering
\begin{tikzpicture}[font=\footnotesize,>=Stealth,
 block/.style={draw=black!72,rounded corners=2pt,align=center,inner sep=4pt,minimum height=8mm},
 line/.style={->,thick,draw=black!80}]
\node[block,fill=black!7,text width=23mm] (old) at (0,0) {Retained procedure\\\(u_g\)};
\node[block,text width=23mm] (trial) at (3.7,0) {Choose and run\\a learning trial};
\node[block,text width=23mm] (data) at (3.7,-1.35) {Rollout evidence\\and its cost};
\node[block,fill=black!7,text width=23mm] (new) at (0,-1.35) {Revised procedure\\\(u_{g+1}\)};
\draw[line] (old)--(trial);
\draw[line] (trial)--(data);
\draw[line] (data)--(new);
\node[block,fill=black!3,text width=55mm] (test) at (1.85,-2.8) {Compare both procedures from matched learner starts on fresh tasks under the same budget};
\draw[line] (new.south)--(new.south |- test.north);
\draw[line,dashed] (old.west)--++(-.28,0) |- (test.west);
\end{tikzpicture}
\caption{Testing a revision to the learning procedure. Both versions have a chance to teach a fresh learner. The dashed path carries the original procedure forward as a control.}
\label{fig:loop}
\end{figure}
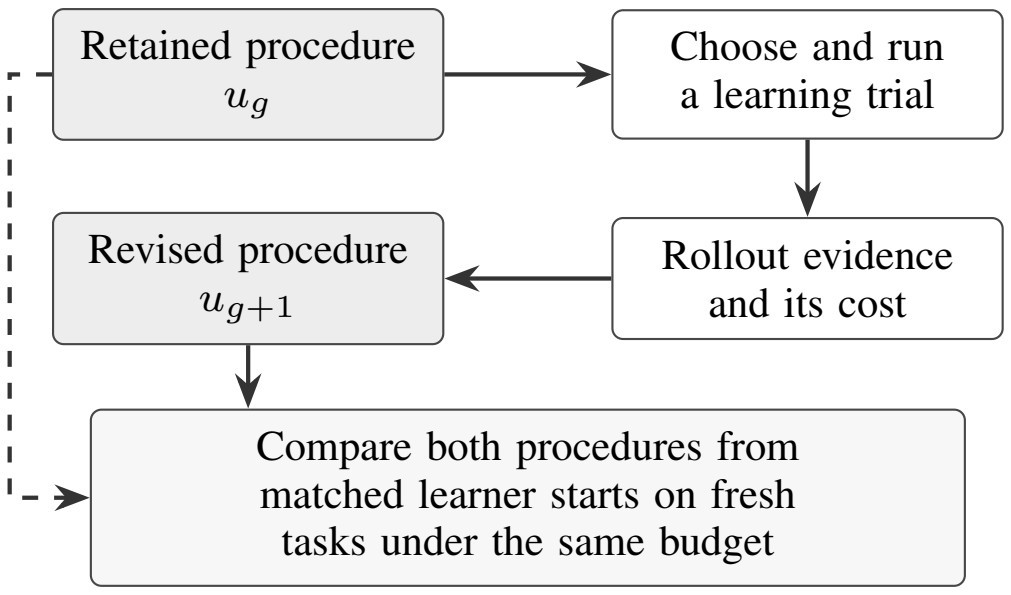

Let \(x_g\) denote what a deployed agent carries at generation \(g\): its policy, callable skills, memory, and, where relevant, physical configuration. Let \(u_g\) denote the procedure that chooses trials, interprets feedback, and decides what to retain. With interaction budget \(B\), one generation can be written as
\begin{align}
 D_g &\sim \mathrm{Collect}(x_g,u_g,\mathcal E_g;B), \label{eq:collect}\\
 x_{g+1} &= \mathrm{Learn}(x_g,D_g;u_g), \label{eq:learn}\\
 u_{g+1} &= \mathrm{Revise}(u_g,D_g,x_{g+1}). \label{eq:revise}
\end{align}
Equation~\eqref{eq:revise} describes a candidate change. Three observations give it empirical content: a trace links the revision to experience, the revised procedure is used in a later learning run, and a comparison estimates what that run gains from inheriting it. Executing Eq.~\eqref{eq:learn} many times can teach a difficult skill. Producing a new trainer establishes that revision was possible. Neither observation measures whether the revised trainer is better at teaching. Figure~\ref{fig:loop} illustrates where that comparison enters.

The distinction is functional. A written reminder to approach a handle from above can be a policy instruction when read during execution. If it is read only by the program that designs practice tasks, it can change which experience the next policy receives. The same file can serve both roles. Running it separately in each role is more informative than classifying it by its extension or by whether it contains natural language. Likewise, weights may store a skill, an improved optimizer, or both. The test is what a fresh learner inherits and what it can subsequently learn.

Meta-learning supplies an instructive precedent. MAML trains an initialization from which a few gradient updates adapt a model to a new task~\cite{maml}. The result concerns ease of adaptation, with a researcher-specified outer objective. Digital agents such as the Darwin G\"odel Machine and AIDE\(^2\) can go further by modifying the code used in subsequent search generations~\cite{dgm,research}. Software experiments can copy the initial state of a system into both arms of a comparison. Reproducing the comparison on hardware requires additional control over scene state, wear, human assistance, and sensing.

\section{Learning from Physical Experience}
\subsection{Which experience enters the next policy?}
RoboCat illustrates the simplest persistent loop. A generalist is adapted to a task, the adapted agent generates more action-labeled experience, and that experience enters training of a subsequent model. The work evaluates adaptation with 100--1000 examples on target tasks and includes multiple real robot embodiments~\cite{robocat}. More diverse data can improve later adaptation even when the recipe that selects and trains each generation is held fixed. AutoRT addresses a different bottleneck: deciding what a fleet should try in a new building. Its 77\,000 real episodes include teleoperated and autonomous executions~\cite{autort}. Treating this as a count of unaided practice trials would obscure the contribution of the operators. The primary evidence concerns orchestration and data diversity.

SOAR asks whether autonomously collected trajectories can improve instruction following in new environments. A vision--language model proposes or assesses tasks and supplies outcome labels. The learning system separates semantic goal generation from visually conditioned goal reaching. The authors report roughly a twofold improvement over their starting policy in unseen environments and release 30\,500 trajectories collected across five tabletop environments~\cite{soar}. This decomposition is consequential. A failed episode may reveal that a target image was inappropriate or that the controller failed to reach an appropriate goal. Only the latter clearly calls for more motor practice.

Other systems obtain supervision from time and intervention. Ghasemipour \emph{et al.} train a model to predict steps remaining, then use that signal for reward shaping and success detection during autonomous practice~\cite{sief}. HIL-SERL uses human interventions during real-robot reinforcement learning~\cite{hil}. RECAP combines demonstrations, on-policy experience, and expert corrections through advantage conditioning. Its evaluations include laundry folding, box assembly, and espresso preparation, where throughput exposes delays hidden by binary completion~\cite{recap}. Evo-RL further selects segments using estimated advantage so even a successful trajectory need not be copied in full~\cite{evorl}. These systems provide strong controls for an RSI study. A proposed change to data collection has to earn its cost against an already competent, feedback-driven policy learner.

\subsection{Failure-directed acquisition and the cost of resets}
EmbodiRSI reconstructs a target setting in simulation, observes a policy's errors there, and uses corrective or targeted demonstrations in later updates. Across 14 subtasks in three tabletop environments, scene-balanced success in simulation rose from 50.4\% to 83.5\% after two updates. In the physical comparison, the authors report 83.1\% with 400 adaptive simulated trajectories and ten real refinement trajectories per subtask, versus 75.0\% with 200 real demonstrations per subtask~\cite{embodirsi}. These are comparisons of data-acquisition regimes. Simulator construction, synthetic experience, and physical demonstrations have different costs. The physical result is evidence of transfer to the reconstructed settings. It does not measure whether the data-selection rule itself improved with each generation.

AdaRSI takes a complementary decision seriously. A manipulation step can fail because the high-level agent calls it badly, or because the current executor lacks the motor capability. The system first tests alternative procedures, then uses temporary fine-tuning to assess the value of collecting data. On RoboCasa365 Composite-Unseen, selective adaptation used 34\% of the GPU time and 36\% of the demonstrations of adapting every substep, with higher success. Its physical example concerns recovering fallen bottles~\cite{ada}. This ablation addresses a question that final success alone cannot answer: which experiment was worth doing? One remaining test is whether the shared record improves that choice on a fresh task when earlier policy weights are withheld.

Practice also requires a way back. Leave No Trace jointly learns a forward policy and a reset policy, using recoverability to decide when to interrupt an attempt~\cite{reset}. Example-based reset learning shows how a learned reset can reduce manual resets and induce a curriculum for the forward agent~\cite{medal}. A more conservative reset rule can raise measured success simply by preserving easy states. Conversely, an improved recovery policy can expose the learner to harder states and temporarily depress its average success. Evaluating progress therefore requires the initial-state distribution, the fraction of trials aborted before action, and the person-time needed to restore the scene.

\section{Choosing Tasks, Rewards, and Environments}
One way to improve later learning is to change the problems a learner sees. POET maintains pairs of simulated environments and agents. A solution evolved in one environment may let an agent make progress in another that direct optimization could not solve~\cite{poet}. PAIRED uses the difference between two agents' returns to identify environments that are challenging yet solvable~\cite{paired}. In both cases a curriculum depends on the learner's capabilities. The rule generating that curriculum remains available for inspection. A system can therefore display an increasingly effective sequence of tasks without discovering a better rule for constructing sequences.

Foundation models widen the design space. OMNI-EPIC generates executable environments and rewards, conditioning proposed challenges on learnability and an inferred notion of interest~\cite{omni}. EmbodiedSmith couples scene and task generation: a scene must support the task, and failure to instantiate a task can trigger edits to the scene. Its downstream policy results connect data diversity to generalization~\cite{smith}. These loops optimize different objects. A more varied simulator can yield a better training set, but still teach a robot the wrong contact dynamics. A policy that succeeds on the generator's own holdout can also exploit regularities shared by its scenes. Transfer to independently designed environments tests whether a generator's improvements survive a change of author.

Reward design exercises a different kind of control. Eureka converts training statistics into feedback for a language model that writes candidate reward functions. Those functions are executable hypotheses about which behavior to reinforce~\cite{eureka}. DrEureka extends this idea to domain randomization and reports real-robot transfer for manipulation and locomotion, including quadruped balancing on a ball~\cite{dreureka}. The physical demonstration establishes that a selected training configuration can transfer. For evidence that real-world experience improved the search procedure, one would also need a trace from a physical failure to a subsequent change in how configurations are proposed, followed by a comparison of the resulting search procedures.

Lou \emph{et al.} extend automated reward design to multi-agent learning in \emph{Agents Trainer}. Language-model agents iteratively revise executable rewards during policy training. The authors evaluate the resulting policies in two simulators and report lower trajectory error and jerk in a transfer test on physical quadrotors~\cite{louAgentsTrainer}. These comparisons support the value of revising the training signal. To isolate a gain in the reward designer itself, one could freeze its initial and final versions and compare the rewards they produce for a fresh task.

An evaluator can inadvertently become part of the curriculum. Suppose success is scored from an overhead camera. With more rounds, the agent learns to bring the target into view, increasing the measured score even if grasp stability is unchanged. If the aim was stable transport, a second view or a post-grasp test can resolve the ambiguity. When a learned evaluator is genuinely useful, its errors should be measured on a held-out sample of both kept and discarded trials. Inspecting only the accepted trials misses false negatives that could prevent an unfamiliar but effective behavior from entering the skill library.

\begin{table*}[t]
\caption{Where the feedback loop closes in representative systems. The final column states what the reported comparison can establish.}
\label{tab:map}
\centering\footnotesize
\renewcommand{\arraystretch}{1.16}\setlength{\tabcolsep}{5pt}
\begin{tabularx}{\textwidth}{@{}P{2.9cm}P{3.2cm}P{3.15cm}Y@{}}
\toprule
\textbf{Study} & \textbf{Retained change} & \textbf{Source of feedback} & \textbf{Scope of the evidence}\\
\midrule
RoboCat~\cite{robocat} & Generalist weights and self-generated training data & Adapted agents on simulated and real robots & A subsequent model can use the experience of earlier agents. The training recipe is supplied.\\
SOAR~\cite{soar} & Goal and control models trained on new experience & Physical tabletop rollouts with model-generated labels & Autonomously collected data improve instruction following in new scenes.\\
DrEureka~\cite{dreureka} & Reward code and randomization settings & Simulation during design, hardware for transfer & Configurations selected in simulation can produce useful physical policies.\\
EmbodiRSI~\cite{embodirsi} & Failure-directed data and adapted policy & Target-specific simulation and physical refinement & Data efficiency in a real-to-sim-to-real pipeline, conditional on constructing the simulator.\\
ASPIRE~\cite{aspire} & Validated repairs in a reusable skill library & Multimodal execution traces in simulation and on hardware & Reuse transfers to unseen tasks. The search and library each contribute to final behavior.\\
ENPIRE~\cite{enpire} & Policy, training code, and infrastructure edits & Repeated real trials, instrumented reset and verification & Physical observations guide experimental decisions. A retained code edit can change future training.\\
SEAR~\cite{sear} & Programs and shared routines under several agent roles & Cross-task and cross-simulator tests, plus physical trials & Matched retries reveal when extended development helps. Human-designed scenes test a further shift.\\
HardwareRSI~\cite{hardware} & Manipulator or sensor design and control & Repeated simulation and a physical gripper-sleeve case & Multiple designs can solve a simulated task. Physical evidence covers a narrower intervention.\\
Yang \emph{et al.}~\cite{harness} & Text guiding the next round of controller revisions & Simulated arm, reserved task families, fresh learning runs & Direct comparison of two improvement procedures. Run-level uncertainty limits the claim.\\
\bottomrule
\end{tabularx}
\end{table*}

\section{What an Embodied Agent Can Inherit}
\subsection{Executable skills and memory}
Voyager made a useful distinction visible in Minecraft: an agent can save an executable skill and call it after the conversation that produced it has ended. Its automatic curriculum, execution feedback, and growing library support exploration in a virtual world~\cite{voyager}. On a robot, the equivalent skill has to tolerate errors in pose estimation, contact, and timing. ASPIRE exposes execution traces so that a coding agent can attribute a failure to a particular operation and preserve the verified repair as guidance for later programs. Its library supported 31\% success on a representative set of unseen long-horizon simulated tasks, against 4\% for the reported prior methods. The paper separately demonstrates skill reuse across robot interfaces and practice on a physical Rubik's Cube task~\cite{aspire}. Those two results support different claims about transfer.

There are also different routes to a cheap executor. Embodied Turing Machines represents task and robot state in code and executes a shared library without calling a foundation model online. The authors report 70.24\% success over 42 RoboDojo bimanual tasks~\cite{turing}. PyRUA-REAL instead places physical exploration at the center of skill development, storing the resulting programs and memories for reuse. It reports mean success of 91.1\% across eight physical tasks and 84.4\% across 42 RoboDojo tasks~\cite{pyr}. Even when two papers use the same suite name, a difference in development models, allowed information, robot APIs, or trial budgets can overwhelm a difference in the improvement mechanism. We therefore interpret these figures within their respective protocols.

A particularly informative control comes from compiling a skill, freezing its files, and testing it on scenes drawn afterward. On seven RoboTwin tasks, Bai \emph{et al.} obtained seven frozen skills covering four tasks. Five skills qualified from the first draft. Inheriting an earlier candidate beat rewriting from scratch in all eight controlled campaigns, whereas the comparison against inheritance alone provided much less evidence that development feedback added value~\cite{compile}. A successful compiled controller and an effective revision mechanism are both useful outputs, but the first can exist without the second. Including failed compilation campaigns in the cost denominator changes what a prospective user would pay per delivered skill.

Memory can have internal structure that individual snippets of code lack. EmbodiEvo represents experiences and their relations in a graph, retrieving paths between observed and desired states. Updating those relations as well as the experiences improved held-out performance on three simulated embodied benchmarks~\cite{embodievo}. Embodied-Harness assigns execution and reflection to different roles, with short- and long-term memory for operational guidance. Its physical evaluation covers three manipulation tasks~\cite{embh}. A useful ablation for either design is to shuffle retrieval links while preserving memory size and inference budget. If performance persists, extra context or additional attempts may account for gains previously credited to the organization of experience.

\subsection{A program for acting and a program for learning}
Adding a skill to a library raises a question about who decides what later agents inherit. In TALKER, user feedback guides plan revision. A successful task program can enter the library provisionally, and a maintainer authorizes its reuse~\cite{louTalker}. Later agents can call the approved program even though the rule for admitting new programs remains fixed.

RoboDoctor illustrates the boundary at execution time. Its records link the reason for an intervention to the attempted action, the observed effect, and the conditions for reuse. The reported archive covers 54 RoboDojo-Sim task entries. It documents how later actions can respond to an earlier failure, while leaving the causal contribution of cross-episode experience open~\cite{doctor}. Replaying a task with its diagnostic memory removed, while preserving the same model and number of attempts, would address that specific gap.

A \emph{harness} here means the code or instructions that determine which tools an agent can call, which records it sees, how progress is checked, and what is preserved for later sessions. This places some harness edits near the action policy and others near the learning procedure. RegenHarness, for example, distinguishes controller termination from verified task completion and describes an approval mechanism for versioned changes. Its quadruped demonstrations show why evidence of intermediate events matters: reaching an endpoint cannot by itself prove that an inspection circuit was completed~\cite{regen}. Demonstrating a working verifier and measuring whether an inherited verifier improves later learning are separate experimental questions.

The distinction also applies to weight changes. In a simulated household setting, Fan \emph{et al.} describe a 27B model that diagnoses wasted responses, edits a tensor between tasks, and retains the edit after comparison with its unmodified self. The accepted change persists across later rounds. Only one edit was retained, and the reported effect depends on model size~\cite{upgrade}. Persistence matters here because it allows the benefit to survive a context reset. Evidence that an agent changed the machinery that produces the \emph{next} beneficial edit would require another comparison. Weight-space and text-space updates face the same burden of attribution.

\section{Learning to Conduct Physical Experiments}
\subsection{When the robot is inside the development loop}
In ENPIRE the physical station is part of the experimental apparatus. It can restore the scene, dispatch a rollout, and return evidence of the outcome to a coding agent. The agent can alter the policy or the program that trains it and then run another experiment. The authors study dexterous tabletop tasks and measure the utilization of both robots and model tokens~\cite{enpire}. These quantities can move in opposite directions. An agent may save tokens by spending longer interpreting one set of traces, while a robot waits idle. A fleet can accelerate parallel experiments only when resets and verification can keep up.

This architecture makes an experimentally accessible claim about scientific work: an agent can use a physical result to revise its next intervention. It also localizes the engineering still done by people. Someone specifies the task, makes reset possible, and decides what physical signal counts as completion. A new station can consume substantial setup time before the first autonomous trial. Portability is therefore best tested by transferring the experimental procedure to a second station and recording which fixtures, verifiers, and recovery steps have to be rebuilt. Reporting just the final success on both stations would miss that cost.

EndoRSI shows what a physical experiment can contribute even when a human authorizes every execution. An insertion strategy supported by offline evidence exhibited hazardous behavior during closed-loop testing. Those failures informed revisions to the policy. In the authors' physical experiments, success rose from 2 of 21 attempts in generation one to 17 of 21 in generation four. A separate assessment used six ex-vivo porcine specimens~\cite{endo}. This is laboratory evidence about policy development. It does not establish clinical effectiveness or isolate a gain in the agent's own method for designing experiments. The human approval boundary makes responsibility for an experimental decision unusually explicit.

\subsection{When the robot itself changes}
Embodiment can also be the object of revision. Bongard, Zykov, and Lipson showed that a physical robot could infer aspects of its own structure through interaction and generate a compensatory gait after damage~\cite{body}. Its body model mediated subsequent behavior. RoboBuilder goes further by connecting fabrication, physical video, and revision of both robot designs and the simulator used to assess them. None of 15 initial designs that passed simulation under public part parameters crossed the physical course. Across the broader study, the team built 135 physical robots. Videos of real failures allowed agents to revise designs and sometimes correct the simulator~\cite{builder}. A correction to the simulator has a different downstream value from a single successful design because future experiments inherit its predictions.

HardwareRSI provides an unusually clear split between simulated and physical evidence. With up to 30 attempts per task, the system solved 33 of 36 simulated manipulation tasks, three using the original hardware and 30 after redesign. Its physical demonstration used a failed lift to motivate gripper sleeves that enabled a box lift~\cite{hardware}. The 36-task denominator belongs to simulation. A further test would install the inherited design procedure on a new robot, give it a comparable fabrication budget, and ask whether it finds viable mechanisms more often than its predecessor. Suitable endpoints include failed builds, person-hours for assembly, and transfer of a design across tasks. A better gripper can solve a task immediately and still teach us little about whether the design procedure improved.

\subsection{Why more rounds can stop teaching}
The 123-round household study is useful precisely because it records an extended failure. Of 486 completed simulated refrigerator rollouts, none placed the condiments on the designated shelf. The system accepted 57 library changes overall, 51 involving perception~\cite{stop}. Recognizing the presence of a shelf was easier to score than identifying the specified shelf in a relation such as \emph{top shelf}. Long-horizon manipulation compounded the problem. If most episodes end during localization or grasping, the learner receives little evidence about placement even when placement is the true limit on task success. More local fixes can then make an early component look better while leaving the end-to-end rate at zero.

SEAR compares extended sessions with fresh attempts and tests transfer across tasks, simulators, and physical scenes. On easier tasks, repeated short attempts can do as well as prolonged development. Shared routines transfer more successfully than task-specific fixes, and agent-designed practice differs from novel human-designed physical scenes~\cite{sear}. A controlled simulation study spanning nine manipulation tasks, 631 configurations, and approximately 28\,000 coding-agent rollouts also finds that the interpretation of feedback can be the bottleneck. More information is useful only if the agent can turn it into an appropriate policy edit~\cite{controlled}. Together these studies identify a diagnostic that can be applied during a run: record which failures actually distinguish two candidate explanations. A long log from an occluded viewpoint may distinguish none.

\section{How to Test an Improved Improver}
\subsection{A comparison with the right unit of replication}
Table~\ref{tab:contrasts} summarizes six comparisons whose denominators are easy to lose in shorthand descriptions. A related control comes from AgenticRobotics. Its recorded training and evaluation process can recover after interruption and enforce criteria for accepting an update. On the single lineage examined, autonomous checkpoint selection did not outperform human selection~\cite{agentloop}. That finding leaves an operational benefit intact: an operator can leave a recoverable experiment unattended. It also identifies the additional comparison required for a claim about the quality of scientific decisions.

The most direct test in our sample holds a simulated arm and its base model fixed while allowing a proposer to rewrite a textual harness. In the experiments of Yang \emph{et al.}, accepted harnesses solved 18--42 additional episodes out of 99 on held-out evaluations. Much of the advantage came from grouping tool calls within a fixed model-request budget. Changing the executor reversed the gain in one comparison~\cite{harness}. These observations support a specific explanation: the harness learned how one model should spend a scarce resource on this robot. They provide weaker evidence for an executor-independent account of the robot's body.

The same study also changed the text instructing the proposer itself. After the authors added a constraint to keep that text independent of robot-specific details, one revised method was promoted. In a fresh comparison, all three runs of the revised method and one of three runs of the original method yielded an improved harness. Pooling held-out episodes produced a positive difference, but three search runs per arm could not resolve the run-level advantage. Two unsafe held-out episodes under the revised method also failed the authors' prespecified safety criterion~\cite{harness}. The comparison illustrates why the inferential unit matters. Scoring another hundred episodes from one retained controller can tighten its success estimate. It does not create another independent opportunity for a search procedure to discover that controller.

\begin{table*}[t]
\caption{Selected within-study contrasts. Each row retains its own denominator, setting, and interpretation.}
\label{tab:contrasts}
\centering\footnotesize
\renewcommand{\arraystretch}{1.16}\setlength{\tabcolsep}{5pt}
\begin{tabularx}{\textwidth}{@{}P{2.65cm}P{3.35cm}Y Y@{}}
\toprule
\textbf{Study} & \textbf{Comparison or unit} & \textbf{Reported result} & \textbf{What limits the inference}\\
\midrule
EmbodiRSI~\cite{embodirsi} & Two policy updates across 14 subtasks in three simulated tabletop settings & Scene-balanced success increased from 50.4\% to 83.5\%. & Target-specific simulation enables repeated diagnosis. Hardware transfer is a separate comparison.\\
AdaRSI~\cite{ada} & Selective vs.\ all-substep adaptation, RoboCasa365 Composite-Unseen & Selective adaptation used 34\% of the GPU time and 36\% of the demonstrations, with higher success. & Measures the allocation of adaptation effort under one suite and comparator.\\
Frozen skills~\cite{compile} & Inherited candidate vs.\ fresh rewrite on held-out RoboTwin layouts & Inheritance won eight of eight controlled campaigns. Five of seven delivered skills qualified on the first draft. & A comparison with inheritance alone attributed less of the gain to development feedback.\\
Household discovery~\cite{stop} & Accumulation over 123 simulated rounds & 57 library changes were accepted. Refrigerator task success was 0 of 486 completed rollouts. & Local test passes and end-to-end success measured different properties.\\
HardwareRSI~\cite{hardware} & Original vs.\ redesigned hardware over 36 simulated tasks & Three tasks succeeded with the original hardware and 30 after redesign. & The separate physical box-lift case is one intervention.\\
Grounded harness revision~\cite{harness} & Fresh inner learning runs under original and revised proposer text & An improved harness emerged in one of three original runs and three of three revised runs. & Episode-level gains coexist with run-level uncertainty and a failed safety criterion.\\
\bottomrule
\end{tabularx}
\end{table*}

\subsection{A paired design for future experiments}
Let \(A(u,x_0;T,B)\) be the learner produced by running procedure \(u\) from start \(x_0\) on development task \(T\) under budget \(B\). Let \(Y_H(u)=J_H(A(u,x_0;T,B))\) be its score on test conditions \(H\) concealed during revision. One estimand for a proposed improvement is
\begin{equation}
\Delta(B)=\mathbb{E}\!\left[Y_H(u_1)-Y_H(u_0)\right].
\label{eq:delta}
\end{equation}
Here the expectation is over task draws, starts, and independent learning runs. We propose reporting \(\Delta(B)\) at several budgets alongside the cost of discovering \(u_1\). This extends the common-start comparisons discussed by Han \emph{et al.}~\cite{physurvey}. A procedure that improves early learning may lose its advantage at saturation. Conversely, one that is costly to discover may still repay that cost across a fleet. Both questions disappear if the only reported statistic is the best checkpoint.

In a tabletop study, for example, one could develop two procedures on drawer-opening tasks and then freeze both. Each procedure would receive the same starting policy and the same number of fresh trials to learn a new family of closures. The evaluator would test the resulting policy on untouched scenes and score full opening, object disturbance, and interventions separately. Trial order should be counterbalanced across stations to separate an algorithm effect from wear or calibration drift. The experiment would record rejected hypotheses as well as accepted ones. This proposed design is an illustration, not an empirical result.

Three controls identify common alternatives. First, compare against fresh retries at the same total budget to measure the benefit of accumulating state. Second, give the control the same inherited policy or library but freeze the mechanism for revising it. This tests how much was already reusable before the latest feedback. Third, when feasible, provide both procedures with identical logged trajectories. Any difference then concerns interpretation or training. A second, interactive comparison restores the ability to choose trials and tests acquisition as well~\cite{physurvey,compile,sear}. Preserve an independent test set in both designs. Tuning stopping rules on that set turns the test itself into a source of training data.

Budget \(B\) should be a vector when resources cannot be exchanged honestly. Robot-hours, simulator steps, model calls, GPU-hours, human interventions, and fabrication time describe different constraints. Measure retained task success after a context reset, learning progress on a fresh task, and backward transfer on earlier tasks. Lifelong benchmarks such as LIBERO can supply task sequences for the latter two measurements~\cite{libero}. For uncertainty, show the distribution over independent learning runs and task families. Interval estimates and aggregate performance profiles are preferable to a single best seed when samples are scarce~\cite{stats}. A rare failure such as contact with a prohibited surface should be reported with its exposure denominator. A policy that stalls before contact can otherwise appear safer merely because it seldom reaches the relevant state.

\section{Open Questions}
\subsection{Which part of a repair transfers?}
Reusable skill libraries often mix perceptual facts, action routines, and advice about diagnosis. Splitting a repair into those parts would make transfer more informative. A new camera viewpoint tests a perceptual assumption. A different gripper tests the action routine. A fresh task with the same base policy tests the diagnostic procedure. Results from ASPIRE, SEAR, and the grounded harness study suggest that these changes can produce very different answers~\cite{aspire,sear,harness}. Saving only the final prompt or executable collapses those answers into one score. An experiment archive that links each accepted edit to a failure trace, a rejected alternative, and a downstream test would permit later investigators to reconstruct the distinction.

AeroWeaver suggests another transfer test: can an agent reuse what it learned about \emph{when} to call a skill? Its catalog is predefined, but execution experience associated with each agent's role changes its preference among skills. Removing the reward-based adjustment was the least damaging ablation on eight of nine simulated tasks~\cite{louAeroWeaver}. One could freeze the catalog, assign the agent a new role, and compare its inherited preferences with preferences learned from scratch under the same trial budget.

\subsection{Can a robot improve its evaluator without moving the target?}
Keeping the verifier fixed makes progress interpretable but can permanently hide failures that its sensors cannot see. Allowing revision may correct those blind spots while making scores incomparable across rounds. One solution is to retain a fixed, independently labeled audit set and rescore it under successive verifiers. When a verifier changes which trajectories enter training, replaying both versions on archived raw observations can reveal whether a later policy gain followed better labels or an easier acceptance rule. RegenHarness supplies one model of versioned decisions, and the 123-round report shows what happens when erroneous local evidence accumulates~\cite{regen,stop}. The challenge becomes harder on hardware if relevant evidence was never measured and cannot be reconstructed from logs.

\subsection{What would count as sustained physical RSI?}
A persuasive demonstration would preserve multiple successive procedure versions, test each on fresh learning problems, and record which versions failed. The tests would include independently reset physical stations and previously learned behaviors. They would also distinguish human edits to the experimental apparatus from changes proposed by the agent. Designing a better curriculum, revising a simulator after a physical failure, and improving a diagnostic rule are plausible forms of progress. The outstanding question is whether their benefits recur across successive generations when the evaluator, access to assistance, and robot-time budget remain comparable~\cite{embodirsi,builder,harness}.

\section{Conclusion}
Embodied self-improvement already changes what robots practice, which data they keep, and which programs or mechanisms they carry into the next task. The strongest physical studies make the experimental loop repeatable enough for an agent to diagnose a failure and act on it. The strongest tests of recursion go one step further and compare what two versions of the learning procedure can teach from matched starts. In the literature reviewed here, transfer of skills and improved use of data are better established than sustained improvement of the physical learning procedure across generations. Pairing a robot's success curve with a lineage of tested procedures, independent runs, and a record of human and physical costs would make that last claim directly testable.

\IEEEtriggeratref{28}
\bibliographystyle{IEEEtran}
\bibliography{references}
\end{document}